\documentclass[10pt,twocolumn,letterpaper]{article}

\usepackage[pagenumbers]{cvpr} 

\definecolor{cvprblue}{rgb}{0.21,0.49,0.74}
\usepackage[pagebackref,breaklinks,colorlinks,allcolors=cvprblue]{hyperref}

\usepackage{pifont}
\usepackage{makecell}
\usepackage{booktabs}
\usepackage{multirow}
\usepackage{colortbl}
\usepackage{array}

\newcommand{\tabincell}[2]{\begin{tabular}{@{}#1@{}}#2\end{tabular}}

\def\confName{CVPR}
\def\confYear{2027}

\definecolor{lightblue}{RGB}{173, 216, 230}
\definecolor{mediumblue}{RGB}{100, 149, 237}
\definecolor{lightpink}{RGB}{255, 182, 193}
\definecolor{lightgreen}{RGB}{144, 238, 144}
\definecolor{mediumgreen}{RGB}{60, 179, 113}
\def\eg{{\em e.g.}}
\def\ie{{\em i.e.}}

\definecolor{mygray}{gray}{0.9}
\definecolor{highlight}{RGB}{238,250,215}

\definecolor{gxred}{RGB}{255, 0, 0}

\title{LongSTVG: A Large-Scale Benchmark for Long-Form \\Spatio-Temporal Video Grounding}

\author{Bing Fan$^{1,*}$ \; Son Phan$^{1,*}$ \; Xueling Zhang$^{2}$ \; Dong Nie$^{3}$ \; Yunhe Feng$^{1}$ \; Yan Huang$^{1}$ \; Heng Fan$^{1,\dagger}$ \\
$^{1}$University of North Texas \;\; $^{2}$Purdue University\;\; $^{3}$Meta Inc 
}

\begin{document}

\maketitle

\begingroup
\renewcommand{\thefootnote}{}
\footnotetext{$^{*}$Equal contribution}
\endgroup

\begin{abstract}
In this paper, we introduce a large-scale benchmark, named \textbf{LongSTVG}, that aims to facilitate the development of long-form spatio-temporal video grounding (LF-STVG). Specifically, LongSTVG contains 8,695 videos with 105.7M frames and covers a wide selection of 301 object categories across diverse scenarios. The video sequences in LongSTVG range from 5 to 10 minutes, with an average length of 7.2 minutes, making it, to date, the longest benchmark for STVG in terms of average video duration. To ensure high quality, all videos in LongSTVG are manually labeled with careful inspection and refinement. To the best  of our knowledge, LongSTVG is the largest benchmark dedicated to LF-STVG. To encourage future research, we present a simple yet effective framework, dubbed \textbf{RET-STVG}, that localizes the target in long videos through a retrieve-then-ground strategy. The retrieval stage first identifies the target-relevant temporal segment with the given textual query and mines additional textual cues. Then, the grounding stage performs spatio-temporal localization in the temporally expanded retrieved segment with provided query and supplementary textual information. By narrowing search space from a long video to a shorter segment and exploring additional target cues, RET-STVG enables more focused spatio-temporal localization, making it well suited for LF-STVG. In extensive experiments on LongSTVG, RET-STVG largely surpasses current models, evidencing its efficacy. Moreover, RET-STVG also achieves promising performance on short-form STVG, showing generability. Through LongSTVG and RET-STVG, we hope to advance further LF-STVG in future research and applications. Our benchmark, and code as well as results will be released at \url{https://github.com/VAIL-Fan/LongSTVG}.
\end{abstract}

\section{Introduction}
\label{intro}

\begin{figure}[!t]
    \centering
    \includegraphics[width=0.98\linewidth]{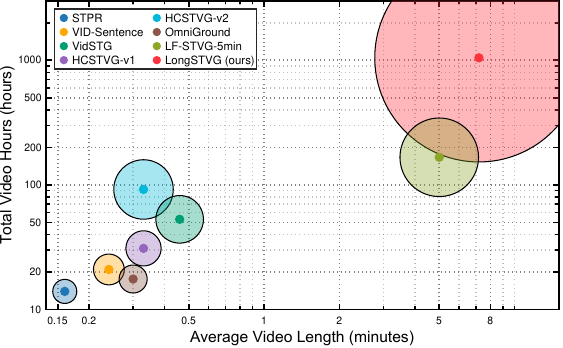}
    \caption{Comparison of representative STVG datasets, comprising STPR~\cite{yamaguchi2017spatio}, VID-Sentence~\cite{chen2019weakly}, VidSTG~\cite{STGRN}, HCSTVG-v1/v2~\cite{hcstvg},  OmniGround~\cite{gao2026omniground}, LF-STVG-5min~\cite{gu2026towards}, and our LongSTVG. The area of each circle is proportional to total number of frames in the corresponding benchmark. Compared to existing benchmarks, LongSTVG is \emph{longer} in average video duration and \emph{larger} in total frame count. \emph{Best viewed in color for all figures.}}
    \label{fig:1}
    \vspace{-3mm}
\end{figure}

Spatio-temporal video grounding (or \textbf{STVG}) aims to locate \emph{spatially} and \emph{temporally} the target from an untrimmed given a textual query~\cite{STGRN}. Owing to its importance in multimodal video understanding, STVG has recently attracted extensive attention and seen rapid progress (\eg,~\cite{STCAT,su2021stvgbert,hcstvg,TubeDETR,zhang2020object,csdvl,cgstvg,wasim2024videogrounding,gu2025knowing,chen2026scanfocus}). In this process, numerous benchmarks (\eg,~\cite{hcstvg,STGRN,gao2026omniground}) have been introduced and played a vital role in training and evaluating different STVG models. However, most current benchmarks are dominated by short-form videos of tens of seconds, with an average length typically \emph{below} one minute (see Fig.~\ref{fig:1}). Such limited video duration hinders the development of practical STVG for real-world scenarios that involve substantially longer videos.

\renewcommand{\arraystretch}{1.00}
\begin{table*}[!t]
\setlength{\tabcolsep}{7pt}
  \centering
  \caption{Summary of LongSTVG and its comparison to existing STVG benchmarks. Please note that, since OmniGround~\cite{gao2026omniground} is not released at this moment, we report its statistics based on available information in the original paper for comparison.}\vspace{-2mm}
  \resizebox{0.99\textwidth}{!}{
    \begin{tabular}{rcccccccccc}
    \Xhline{1.2pt}
    \rowcolor[HTML]{f2f3f4} Benchmark & Year  & Videos & \tabincell{c}{Object\\classes} & \tabincell{c}{Mean\\frames} & \tabincell{c}{Total\\frames} & \tabincell{c}{Mean\\duration} & \tabincell{c}{Total\\duration} & \tabincell{c}{Total\\objects} & \tabincell{c}{Num. of\\queries} & \tabincell{c}{Dataset\\Goal} \\
    \hline\hline
    \textbf{STPR}~\cite{yamaguchi2017spatio}  & 2017  & 5,293 & 1     & 260   & 1.4M  & 9.5 sec & 14 hours & 5,828 & 30,365 & SF-STVG \\
    \textbf{VID-Sentence}~\cite{chen2019weakly} & 2019  & 5,318 & 30    & 294   & 2.3M  & 14.2 sec & 21 hours & 7,654 & 7,654 & SF-STVG \\
    \textbf{VidSTG}~\cite{STGRN} & 2020  & 6,924 & 79    & 798   & 5.5M  & 27.6 sec & 53 hours & 6,924 & 99,943 & SF-STVG \\
    \textbf{HCSTVG-v1}~\cite{hcstvg} & 2021  & 5,660 & 1     & 522   & 3.0M  & 20.0 sec & 31 hours & 5,660 & 5,660 & SF-STVG \\
    \textbf{HCSTVG-v2}~\cite{hcstvg} & 2021  & 16,544 & 1     & 522   & 8.6M  & 20.0 sec & 92 hours & 16,544 & 16,544 & SF-STVG \\
    \textbf{OmniGround}~\cite{gao2026omniground} & 2026  & 3,475 & 81    & 546   & 1.9M  & 18.0 sec & 17 hours & -  & -  & SF-STVG \\
    \textbf{LF-STVG-5min}~\cite{gu2026towards} & 2026  & 2,000 & 1     & 7,800 & 15.0M & 5.0 min & 167 hours & 2,000 & 2,000 & LF-STVG \\
    \hline
    \rowcolor[HTML]{FAFFE5} \textbf{LongSTVG} (ours) & 2026  & 8,695 & 301   & 12,151 & 105.7M & 7.2 min & 1,046 hours & 29,996 & 29,996 & LF-STVG \\
    \Xhline{1.2pt}
    \end{tabular}}
  \label{tab:BenchComp}%
  \vspace{-2mm}
\end{table*}%

To mitigate this, recent research has explored \emph{long-form STVG} (LF-STVG), which aims to locate a target from long-term videos. To this end, a new benchmark~\cite{gu2026towards} is designed. This benchmark has three video-duration settings, including LF-STVG-1min/3min/5min, offering sequences of 1, 3, and 5 minutes, thereby facilitating the evaluation of STVG methods on longer videos. Despite this, it has several limitations: \textbf{(1) \emph{lack of dedicated long-form training data}.} The benchmark from~\cite{gu2026towards} is primarily introduced for evaluation, \emph{without} dedicated long-form training videos, which restricts the development of LF-STVG models that can directly learn and benefit from long videos. \textbf{(2) \emph{limited target categories}}. Existing dataset in~\cite{gu2026towards} focuses mainly on human targets. This hinders the development and evaluation of general LF-STVG models that are expected to ground targets of diverse classes. \textbf{(3) \emph{inadequate long-form challenges}.} The dataset of~\cite{gu2026towards} is built by extending the videos originally collected for short-form STVG (SF-STVG). Although this produces longer sequences, the textual descriptions of targets and annotations remain centered on original short-form segments, restricting diversity of challenges represented in LF-STVG. These limitations hinder further progress in LF-STVG.

To address the aforementioned limitations of the existing dataset, we introduce a large-scale benchmark, \textbf{\emph{LongSTVG}}, which is dedicated to facilitating LF-STVG research by supporting both training and evaluation while covering diverse classes and long-form challenges. Specifically, LongSTVG comprises 8,695 videos with 105.7M frames. To ensure the diversity of LongSTVG, these videos are selected from 301 classes from various scenes. Each sequence in LongSTVG ranges from 5 to 10 minutes, with an average length of 7.2 minutes, totaling 1,046 hours. For high-quality annotations, all videos in LongSTVG are manually labeled and undergo multiple rounds of inspection and refinement. To the best of our knowledge, LongSTVG is to date the \emph{longest} benchmark in terms of both average and total video duration and the \emph{largest} in terms of total frame count (see again Fig.~\ref{fig:1}). In addition, it is the \emph{first} dedicated LF-STVG benchmark to support both model training and evaluation.

Moreover, to facilitate future research in developing LF-STVG models, we introduce a simple but effective method, named \textbf{\emph{RET-STVG}}. To deal with the challenge of localizing targets over extended temporal contexts, RET-STVG adopts a \emph{retrieval-then-ground} framework. In specific, the retrieval stage identifies a target-relevant temporal segment using the given textual query. In this work, we use a multimodal LLM (MLLM) for retrieval because of its strong temporal understanding capacity. To improve retrieval quality, we employ a query-guided inverse transform sampling strategy~\cite{gentle2003random} that balances frame relevance and temporal coverage when sampling long videos for MLLM-based retrieval, leading to better performance. Besides, we leverage the MLLM to extract supplementary textual cues about the target during retrieval, which could further assist subsequent target localization. In the grounding stage, we perform spatio-temporal localization within the temporally expanded retrieved segment using provided query and additional textual cues. We design this grounding stage to be model-agnostic, therefore enabling flexible integration of existing STVG methods into our framework. By narrowing search space and leveraging additional target cues, RET-STVG enables more focused and informed localization, alleviating the challenge posed by long videos and thus making it well suited for LF-STVG.

It is worth noting, although our RET-STVG shares a two-stage design with~\cite{gao2026omniground}, it significantly differs in three aspects. First, unlike~\cite{gao2026omniground} that employs an MLLM with uniform sampling for temporal localization, our RET-STVG introduces a query-guided inverse transform sampling for MLLM-based retrieval in long videos, which balances frame relevance and temporal coverage to improve retrieval quality. Second, we further apply MLLM to derive supplementary textual cues of the target, rather than relying only on the query, for subsequent localization. Third, the work of~\cite{gao2026omniground} uses a segmentation model to achieve localization. Differently, our RET-STVG adopts a model-agnostic grounding stage compatible with existing STVG models, enabling fine-grained localization and temporal boundary refinement for LF-STVG.

To validate the effectiveness of RET-STVG, we conduct extensive experiments on LongSTVG by integrating it with existing STVG models. The results demonstrate that RET-STVG consistently improves the performance of baselines and outperforms existing methods, evidencing its effectiveness and flexibility for LF-STVG. Furthermore, we evaluate RET-STVG on SF-STVG benchmarks and achieve state-of-the-art results, showing its generalizability and applicability across different video durations.

In summary, we make the following contributions: \ding{171} We introduce LongSTVG, a large-scale benchmark, comprising 8,695 videos and 105.7M frames, dedicated to LF-STVG; \ding{170} We propose a simple yet effective framework, RET-STVG, to facilitate future research on LF-STVG; \ding{168} In experiments on LongSTVG, RET-STVG achieves promising results, establishing a solid reference for future LF-STVG research.

\begin{figure*}[!t]
    \centering
    \includegraphics[width=0.98\linewidth]{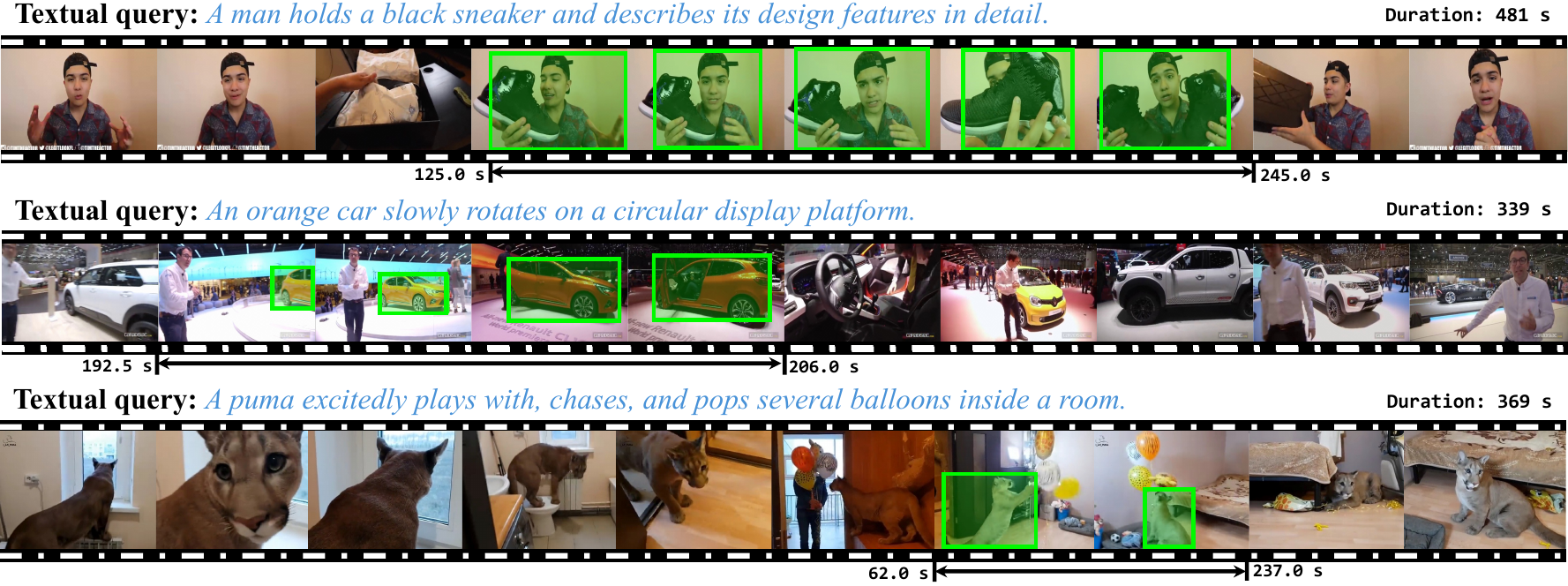}\vspace{-2mm}
    \caption{Visualization of annotation examples in our LongSTVG. Each example presents a long-form video with its corresponding textual query, where the green bounding boxes indicate the target of interest and the temporal interval denotes its temporal segment.}
    \label{fig:example}
    \vspace{-3mm}
\end{figure*}

\section{Related Work}
\label{rel_work}

\textbf{STVG Benchmarks.} To foster the development of STVG, many benchmarks have been introduced. The work of~\cite{yamaguchi2017spatio} presents STPR for spatio-temporal pedestrian grounding in trimmed videos. In~\cite{chen2019weakly}, VID-Sentence is proposed to locate objects from 30 categories. For more practical STVG, the work of~\cite{hcstvg} introduces HCSTVG-v1 for localizing human from untrimmed videos, making it challenging but more realistic. Later, HCSTVG-v1 is extended to HCSTVG-v2 by including extra videos. Unlike HCSTVG-v1/v2 containing only human class, VidSTG~\cite{STGRN} comprises 79 categories for grounding in untrimmed videos, aiming at more generic STVG. In~\cite{gao2026omniground}, OmniGround is developed to facilitate STVG in more complicated scenarios. The work of~\cite{yao2025omnistvg} introduces BOSTVG to locate all targets in the query. Unlike the above benchmarks for SF-STVG, the work of~\cite{gu2026towards} introduces LF-STVG-1min/3min/5min, by extending the validation set of HCSTVG-v2, to explore LF-STVG. Our LongSTVG is also introduced for LF-STVG. However, \emph{\textbf{different from}}~\cite{gu2026towards} that mainly focuses evaluation on long videos and contains only human targets, LongSTVG supports both training and evaluation on long-term sequences and covers diverse target categories and more diverse long-form challenges. Tab.~\ref{tab:BenchComp} summarizes LongSTVG and its comparison to existing datasets.

\vspace{0.3em}
\noindent
\textbf{STVG Algorithms.} STVG aims at predicting a tube within the video that corresponds to the textual query. Early methods (\eg,~\cite{2d-tan,pcc,mmn,STGRN,STVGBert}) often first apply a pre-trained object detector (\eg,~\cite{faster}) to generate object proposals, and then select proposals based on the textual expression. Despite simplicity, these methods are easily limited by the object detector. Recent methods (\eg,~\cite{STCAT,csdvl,talal2023video,cgstvg,gu2025knowing,chen2026scanfocus}), inspired by DETR~\cite{dert}, propose end-to-end frameworks that directly generate tubes for target localization, showing better results. Motivated by powerful capabilities of MLLMs, the methods of~\cite{li2025llava,yang2025unleashing} propose adapting MLLM for STVG. In~\cite{gao2026omniground}, MLLM is first employed to perform temporal localization and a segmentation model is then utilized to achieve spatial localization. Unlike previous approaches that mainly focuses on SF-STVG, the work of~\cite{gu2026towards} introduces an auto-regressive Transformer architecture for LF-STVG. While our RET-STVG also targets LF-STVG, it \emph{\textbf{differs from}}~\cite{gu2026towards} by adopting a retrieval-then-ground strategy. By narrowing search space from the entire long video to a shorter target-relevant segment, RET-STVG enables more focused spatio-temporal localization for accurate LF-STVG performance.

\vspace{0.3em}
\noindent
\textbf{Long-Term Benchmarks.} Long-term visual understanding has drawn extensive attention over the past decade. In order to facilitate progress in this direction, numerous long-term benchmarks have been introduced for diverse tasks, including video captioning~\cite{islam2024video}, video-language understanding~\cite{wu2024longvideobench,fu2025video,wang2025lvbench}, video quality understanding~\cite{nema2026longvqubench}, segmentation~\cite{hong2023lvos,liang2026long} and tracking~\cite{fan2019lasot,tang2023egotracks}, temporal video grounding~\cite{soldan2022mad,grauman2022ego4d}. \emph{\textbf{Unlike}} the aforementioned benchmarks, our LongSTVG is specially built for LF-STVG. By providing long-form videos, we hope LongSTVG can serve as a cornerstone benchmark for advancing LF-STVG research.

\begin{figure*}[!t]
    \centering
    \includegraphics[width=\linewidth]{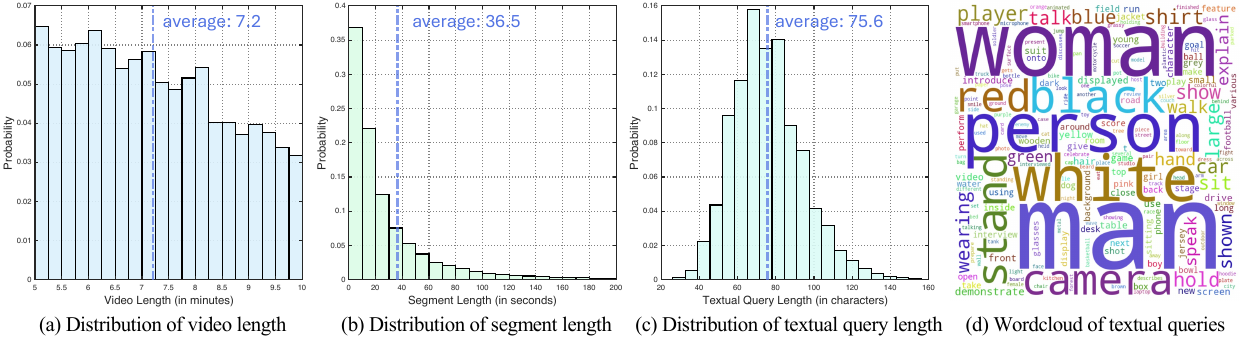}\vspace{-2mm}
    \caption{Representative statistics on LongSTVG, comprising the distributions of video length (in minutes) in image (a), temporal segment length (in seconds) in image (b),  textual query length (in characters) in image (c), and wordcloud of queries in image (d).}
    \label{fig:statistic}
    \vspace{-3mm}
\end{figure*}

\section{The Proposed LongSTVG}
\label{longstvg}

\subsection{Construction Principle}

Our goal is to offer a large-scale dedicated platform for LF-STVG. We follow several principles in dataset construction: 
\begin{itemize}
\item \emph{\textbf{Dedicated benchmark.}} LongSTVG aims at serving as a dedicated platform for LF-STVG by providing long-term videos. To this end, each video sequence in LongSTVG requires to last at least 5 minutes to ensure sufficient long-term temporal coverage for the LF-STVG task. 

\item \emph{\textbf{Diverse categories.}} An important goal of LongSTVG is to foster general LF-STVG that is capable of locating the targets from different categories in the wild. For this purpose, LongSTVG is expected to contain at least 200 categories in broad and diverse contexts for grounding.

\item \emph{\textbf{High-quality annotation.}} High-quality annotation is essential for the benchmark in both training and evaluation. In LongSTVG, we ensure high quality by providing precise manually labeled spatial-temporal box tubes for each video with careful inspection and refinement.
\end{itemize}

\subsection{Data Acquisition}

Our LongSTVG aims at facilitating LF-STVG by covering rich object classes from diverse scenarios. To this end, 301 target categories that are suitable for spatio-temporal video grounding are chosen in LongSTVG. Following~\cite{yao2025omnistvg}, we select these classes from different resources, including ImageNet~\cite{deng2009imagenet} and V3Det~\cite{wang2023v3det}, and organize them in a hierarchical structure. Due to limited space, we provide details of these categories in the \emph{supplementary material}.

After determining classes in LongSTVG, we then source videos from YouTube for each category. The reason to use YouTube is because it is current the largest video platform and contains massive real-world videos. In LongSTVG, all video sequences are collected under the \emph{Creative Commons License} and utilized for \emph{research purpose only}. Initially, we have collected over 10K videos. These videos are then carefully inspected by our experts (\eg, students working on the related topics) to validate their availabilities for LF-STVG, guided by construction principles. After this process, 8,695 qualified videos are left. For each sequence, we remove the irrelevant content and only preserve an usable clip for LF-STVG. For each clip, depending its length, we offer a varying number of textural queries, averaging 3.45 queries per clip. Each query specifies a target of interest for grounding.

Eventually, we compile a large-scale benchmark, dubbed LongSTVG, for LF-STVG. Our LongSTVG contains 8,695 videos with 105.7M frames and covers 301 classes from diverse scenes. Its videos range from 5 minutes to 10 minutes, averaging 7.2 minutes and totaling 1,046 hours. LongSTVG consists of 30K textural queries for grounding, and the average segment length for these queries is 36.5 seconds. Compared to current datasets, LongSTVG is the longest and contains more classes, making it more desirable for general LF-STVG. Tab.~\ref{tab:BenchComp} compares LongSTVG and other benchmarks. 

\renewcommand{\arraystretch}{1.015}
\begin{table}[!t]
  \setlength{\tabcolsep}{4pt}
  \centering
  \caption{Comparison of the training
and testing sets in LongSTVG.}\vspace{-1mm}
  \hspace*{-2mm}
  \resizebox{0.98\linewidth}{!}{
    \begin{tabular}{rccccc}
    \Xhline{1.2pt}
    \rowcolor[HTML]{f2f3f4} & Videos & \tabincell{c}{Mean\\frames} & \tabincell{c}{Total\\frames} & \tabincell{c}{Mean\\duration} & \tabincell{c}{Num. of\\queries}\\
    \hline\hline
    \textbf{LongSTVG$_{\text{Tra}}$} & 6,950 & 12,059 & 83.8M & 7.17 min & 24,001 \\
    \textbf{LongSTVG$_{\text{Tst}}$} & 1,745 & 12,520 & 21.9M & 7.42 min & 5,995\\
    \Xhline{1.2pt}
    \end{tabular}}%
  \label{tab:tra_tst}%
  \vspace{-2mm}
\end{table}%

\subsection{Data Annotation}

Similar to existing benchmarks~\cite{hcstvg,STGRN}, each textual query in the video of LongSTVG is provided two types of annotations, including start/end timestamps for temporal localization and  bounding boxes for spatial localization. More specifically, given a textual query, we first identify its corresponding temporal segment in the video, and label its start and end timestamps. Next, we annotate the target of interest for the textual query by providing a set of bounding boxes for each frame within its corresponding temporal segment.

To ensure high-quality annotations, we use a multi-round strategy as in~\cite{yao2025omnistvg}. Concretely, several experts first annotate start and end timestamps for textual queries in each video. Afterwards, we form a few annotation teams for bounding box annotation. Each team, comprising an expert and a few volunteers, manually labels the temporal segment for each query. After this initial round, the spatial-temporal tube annotations are sent to a validation team containing three experts for inspection. If the annotations do not receive unanimous agreement from all experts, they are sent back to the original labeling team for refinement based on the feedback from validation team. We repeat this process until annotations of all videos are qualified. Fig.~\ref{fig:example} shows a few annotation examples for long videos in LongSTVG, and more are demonstrated in the \emph{supplementary material}.

\vspace{0.3em}
\noindent
\textbf{Statistics of annotations.} For a better understanding of our LongSTVG, we further show some representative statistics in Fig.~\ref{fig:statistic}, comprising the distributions of video length, temporal segment length, textual query length, and wordcloud of queries. We can observe that LongSTVG is characterized by long videos and temporal segments for LF-STVG.

\begin{figure*}[!t]
    \centering
    \includegraphics[width=0.96\linewidth]{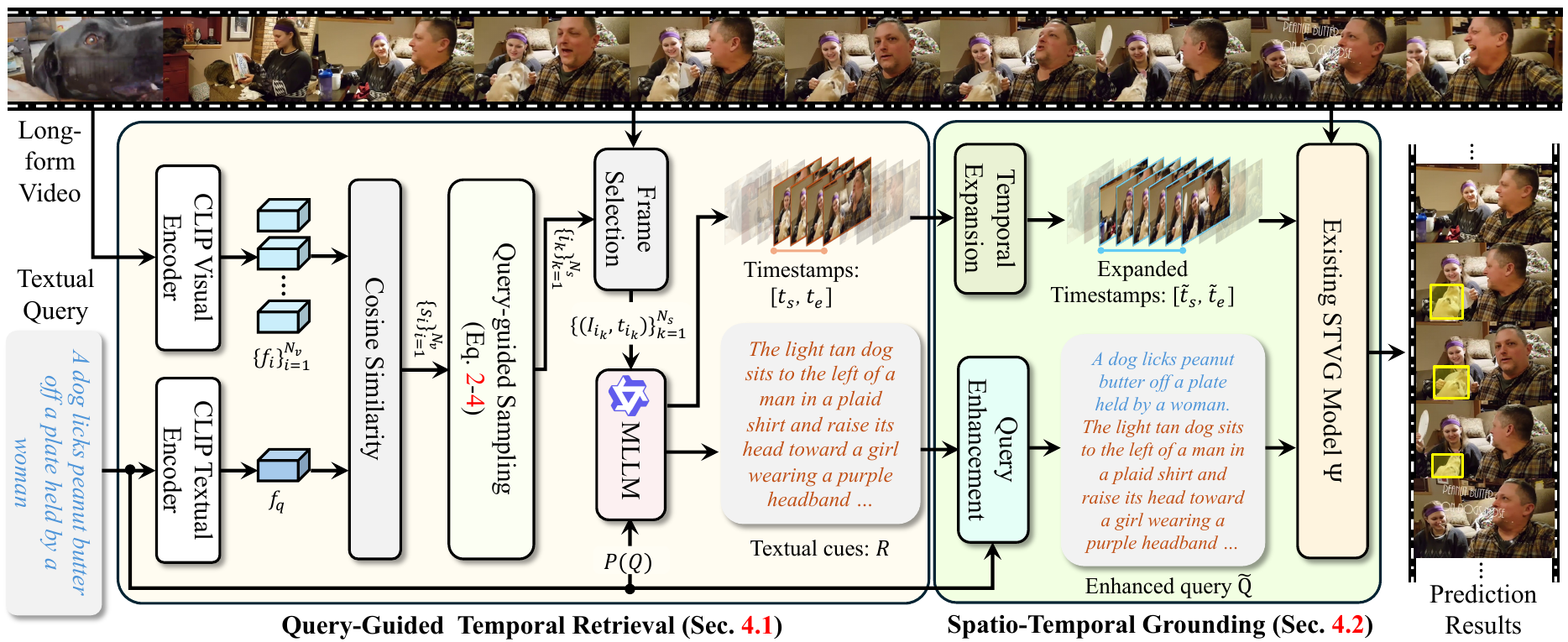}\vspace{-2mm}
    \caption{Overview of the proposed RET-STVG framework. RET-STVG consists of two stages, including query-guided temporal retrieval for temporal localization and supplementary cue extraction and model-agnostic spatio-temporal grounding for target localization.}
    \label{fig:framework}
    \vspace{-2mm}
\end{figure*}

\subsection{Dataset Split and Evaluation Metric}

\textbf{Dataset Split.} LongSTVG contains 8,695 video sequences. We employ 80\% of the videos for training, and the rest 20\% for evaluation. Eventually, the training set, LongSTVG$_{\text{Tra}}$, has 6,950 video sequences with 83.8M frames, and the test set, LongSTVG$_{\text{Tst}}$, consists of 1,745 sequences with 21.9M frames. Tab.~\ref{tab:tra_tst} shows the  comparison of LongSTVG$_{\text{Tra}}$ and LongSTVG$_{\text{Tst}}$, and the splits will be released with our data.

Moreover, to facilitate a more detailed analysis of model performance across scales, we divide queries (\ie, targets) in LongSTVG$_{\text{Tst}}$ into three subsets based on the average target area within their corresponding temporal segments, denoted as LongSTVG$_{\text{Tst}}$-S containing 1,990 queries with target areas in [0, 2.5$\times10^4$) pixels, LongSTVG$_{\text{Tst}}$-M containing 2,094 queries with target areas in [2.5$\times10^4$, 7.5$\times10^4$] pixels, and LongSTVG$_{\text{Tst}}$-L containing 1,911 queries with target areas larger than 7.5$\times10^4$ pixels. Please note, a video may appear in multiple subsets due to different queries.

\vspace{0.3em}
\noindent
\textbf{Evaluation Metric.} Following~\cite{hcstvg,STGRN}, we apply m\_tIoU, m\_vIoU, and vIoU@R as evaluation metrics. m\_tIoU measures temporal grounding performance by computing the average tIoU score, m\_vIoU measures the spatial grounding performance by calculating the average of vIoU scores, and vIoU@R measures the performance using ratios of samples with vIoU greater than R. For details, please refer to~\cite{TubeDETR}.

\section{The Proposed RET-STVG}

\textbf{Overview.} We propose RET-STVG, a \emph{retrieve-then-ground} framework for LF-STVG. As shown in Fig.~\ref{fig:framework}, RET-STVG contains two stages, comprising query-guided temporal retrieval (Sec.~\ref{retrieval}) and spatio-temporal grounding (Sec.~\ref{grounding}). In the first retrieval stage, we utilize an MLLM to retrieve a target-relevant temporal segment and extract supplementary textual cues of target. To improve retrieval quality, a query-guided inverse transform sampling strategy is employed. In the second grounding stage, we expand the retrieved segment to preserve surrounding temporal context and adopt a model-agnostic method that integrates existing STVG models for spatio-temporal localization with the given query and supplementary textual cues.

\subsection{Query-Guided Temporal Retrieval}
\label{retrieval}

The goal of temporal retrieval is to identify a target-relevant temporal segment and extract the supplementary target cues using an MLLM. Uniformly sampling a fixed number of frames from long-form videos may overlook important target information for MLLM-based retrieval, degrading performance. To address this issue, we employ a query-guided sampling strategy which leverages the frame-query similarity to select more informative frames for temporal retrieval.

Specifically, given a long-form video $\mathcal{V}$, we first sample $N_v$ frames $\{I_i\}_{i=1}^{N_v}$ from it at 1 frame per second (fps). Afterwards, we calculate the similarity between each frame $I_i$ and the textual query $Q$ using a frozen CLIP model~\cite{radford2021learning} for its excellent performance. Concretely, let $f_i=\Phi_\text{CLIP}^{v}(I_i)$ and $f_q=\Phi_\text{CLIP}^{t}(Q)$ denote features of frame $I_i$ and the textual query, where $\Phi_\text{CLIP}^{v}(\cdot)$ and $\Phi_\text{CLIP}^{t}(\cdot)$ are visual and textual encoders of CLIP. Next, we calculate the cosine similarity $s_i$ between frame $I_i$ and the textual query $Q$, as follows,
\begin{equation}
\setlength{\abovedisplayskip}{5pt}
\setlength{\belowdisplayskip}{5pt}
s_i=\phi_{\text{cos}}(f_i,f_q)
\end{equation}
where $\phi_{\text{cos}}(\cdot,\cdot)$ denotes the cosine similarity function. 

With $\{s_i\}_{i=1}^{N_v}$, a straightforward approach is to select the top-$N_s$ frames with the highest similarity scores, where $N_s$ denotes the number of frames sampled for MLLM. Yet, this strategy may concentrate sampled frames in a few highly relevant temporal regions, resulting in limited temporal coverage and potentially overlooking important information for localization. To mitigate this, motivated by~\cite{liu2025bolt}, we employ the inverse transform sampling (ITS) approach~\cite{gentle2003random} that balances visual-textual relevance and temporal coverage, providing more informative cues for subsequent MLLM-based retrieval and supplementary textual cue extraction. 

In specific, ITS is a sampling technique drawing samples from a specified probability distribution through its inverse cumulative distribution function (CDF). In our method, we construct this distribution based on frame-query similarity scores, so that more frames are allocated to query-relevant temporal regions. To this end, we first standardize the similarity scores $\{s_i\}_{i=1}^{N_v}$ using z-score normalization and then apply softmax to obtain sampling probabilities, as follows,
\begin{equation}
\setlength{\abovedisplayskip}{6pt}
\setlength{\belowdisplayskip}{6pt}
z_i=\frac{s_i-\mu_s}{\sigma_s} \quad p_i=\frac{\text{exp}(z_i)}{\sum_{h=1}^{N_v}(\text{exp}(z_h))}
\end{equation}
where $\mu_s$ and $\sigma_s$ represent mean and standard deviation of $\{s_i\}_{i=1}^{N_v}$, and $p_i$ is the sampling probability. The cumulative distribution function $F(i)$ is then computed as follows,
\begin{equation}
\setlength{\abovedisplayskip}{6pt}
\setlength{\belowdisplayskip}{6pt}
F(i)=\sum\nolimits_{j=1}^{i}p_j \quad i=1,\cdots,N_v
\end{equation}
Finally, we sample $N_s$ video frames by mapping uniformly spaced quantiles through the inverse CDF of $F(i)$ via
\begin{equation}
\setlength{\abovedisplayskip}{6pt}
\setlength{\belowdisplayskip}{6pt}
    i_k=\min\{i\mid F(i)\geq (k-0.5)/N_s\} \quad k=1,\cdots,N_s
\end{equation}
where $i_k$ represents the index of the $k^{\text{th}}$ selected frame.

With $\{i_k\}_{k=1}^{N_s}$ and $\{I_i\}_{i=1}^{N_v}$, we select frames $\{I_{i_k}\}_{k=1}^{N_s}$ from the video, and apply an MLLM for temporal retrieval. Since this process involves understanding the referred target, we further extract supplementary textual cues of target to facilitate subsequent grounding. In specific, we first associate each selected frame with its timestamp and then feed them into MLLM together with a prompt consisting of the textual query $Q$ and predefined instructions, as follows,
\begin{equation}
\setlength{\abovedisplayskip}{6pt}
\setlength{\belowdisplayskip}{6pt}
    (t_s,t_e,R)=\mathtt{MLLM}(\{I_{i_k},t_{i_k}\}_{k=1}^{N_s},P(Q))
\end{equation}
where $t_{i_k}$ is the timestamp of $I_{i_k}$, and $P(Q)$ is the prompt formed by $Q$ and predefined instructions. $t_s$ and $t_e$ are predicted start and end timestamps, respectively, and $R$ represents the target textual cues extracted via MLLM reasoning.

\subsection{Spatio-Temporal Grounding}
\label{grounding}

Given predicted temporal segment $[t_s,t_e]$ and textual cues $R$, we perform fine-grained spatio-temporal grounding. To account for potential inaccuracies in temporal retrieval, we first perform temporal expansion on both sides of the predicted segment, as follows,
\begin{equation}
\setlength{\abovedisplayskip}{6pt}
\setlength{\belowdisplayskip}{6pt}
\tilde{t}_s = \max(0,t_s-\alpha\Delta t)  \quad
\tilde{t}_e = \min(T,t_e+\alpha\Delta t) 
\end{equation}
where $\Delta t=t_e-t_s$, $T$ represents the video duration, and $\alpha$ controls the expansion ratio. Meanwhile, we selectively incorporate the supplementary cues $R$ into the original query $Q$ to obtain an enhanced query $\tilde{Q}$ (see details in the \emph{supplementary material} due to limited space).

Given the expanded video segment $\mathcal{V} {[\tilde{t}_s,\tilde{t}_e]}$ and the enhanced query $\tilde{Q}$, we employ an existing model for spatial-temporal target localization, as follows,
\begin{equation}
\setlength{\abovedisplayskip}{6pt}
\setlength{\belowdisplayskip}{6pt}
(\delta_s,\delta_e,\mathcal{B})
=\Psi(\mathcal{V}{[\tilde{t}_s,\tilde{t}_e]},\tilde{Q})
\end{equation}
where $\delta_s$ and $\delta_e$ denote the predicted start and end timestamps in the expanded segment, which are mapped back to the original video timeline to obtain the  final timestamps via $\mathcal{H}_s=\delta_s+\tilde{t}_s$ and $\mathcal{H}_e=\delta_e+\tilde{t}_s$, and $\mathcal{B}$ represents the predicted target boxes. Here, $\Psi(\cdot,\cdot)$ denotes an STVG model. Our framework is model-agnostic, allowing different existing STVG models (\eg,~\cite{STCAT,cgstvg,gu2025knowing}) to be directly integrated without architectural modifications.

\subsection{Optimization}
\label{opt}

We optimize the RET-STVG in two stages. In the first stage, we fine-tune the MLLM using LoRA~\cite{HuSWALWWC22} for temporal retrieval and textual cue generation. Groundtruth timestamps serve as supervision for temporal localization, while supplementary textual cues generated by a larger frozen model (\ie,~Qwen3-VL-8B-Instruct~\cite{qwen3}) based on groundtruth segments are used as pseudo-labels. The MLLM is trained using an autoregressive cross-entropy loss.

In the second stage, we train the existing STVG model for spatio-temporal grounding. We construct the training clip from using the expanded segment predicted in the first stage and adjust groundtruth annotations according to their temporal overlap. Afterwards, we train the STVG model following its original setting without modification.

Due to space limitation, more details of the optimization are provided in the \emph{supplementary material}.

\section{Experiments}

\textbf{Implementation.} Our RET-STVG is implemented with PyTorch~\cite{paszke2019pytorch}.
We use CLIP ViT-L/14~\cite{radford2021learning} to compute query-frame similarities, with each frame resized to $224\times224$.
In the first stage, we employ Qwen3-VL-2B-Instruct~\cite{qwen3} as the MLLM and fine-tune it using LoRA~\cite{HuSWALWWC22} with the rank of 16 and the scaling factor of 32.
The number of selected frames, $N_s$, is empirically set to 128, with the shorter side of each frame resized to 256 pixels before being fed into MLLM. We fine-tune MLLM for one epoch with a learning rate of $1\times10^{-4}$ and a gradient accumulation step of 8. In the second stage, $\alpha$ is empirically set to 0.25. We adopt three existing STVG models, including STCAT~\cite{STCAT}, CG-STVG~\cite{cgstvg}, and TA-STVG~\cite{gu2025knowing}, in our second stage of our RET-STVG, resulting in three variants denoted as RET-STVG$_{\text{ST}}$, RET-STVG$_{\text{CG}}$, and RET-STVG$_{\text{TA}}$. Each adopted STVG model is trained using its own training settings without architectural modifications. Our code will be released.

\renewcommand{\arraystretch}{0.98}
\begin{table*}[!t]
\setlength{\tabcolsep}{5pt}
  \caption{Comparison with other methods on LongSTVG$_{\text{Tst}}$ and different subsets. Higher values indicate better performance for all metrics.}\vspace{-1mm}
  \resizebox{0.99\textwidth}{!}{
    \begin{tabular}{rcccccccccc}
    \Xhline{1.2pt}
    & \multicolumn{4}{c}{Overall}   & \multicolumn{2}{c}{LongSTVG$_{\text{Tst}}$-S} & \multicolumn{2}{c}{LongSTVG$_{\text{Tst}}$-M} & \multicolumn{2}{c}{LongSTVG$_{\text{Tst}}$-L} \\
    \cmidrule(lr){2-5} \cmidrule(lr){6-7} \cmidrule(lr){8-9} \cmidrule(lr){10-11}
    Methods & m\_tIoU & m\_vIoU & vIoU@0.3 & vIoU@0.5 & m\_tIoU & m\_vIoU & m\_tIoU & m\_vIoU & m\_tIoU & m\_vIoU \\
    \hline\hline
    TubeDETR~\cite{TubeDETR}\textcolor{lightgray}{\textsubscript{[CVPR'22]}} & 5.0   & 2.1   & 1.7   & 0.3   & 3.9   & 1.0   & 5.3   & 2.3   & 5.7   & 3.1 \\
    STCAT~\cite{STCAT}\textcolor{lightgray}{\textsubscript{[NeurIPS'22]}} & 5.3   & 2.3   & 1.7   & 0.5   & 4.2   & 1.0   & 5.6   & 2.4   & 6.1   & 3.3 \\
    CG-STVG~\cite{cgstvg}\textcolor{lightgray}{\textsubscript{[CVPR'24]}} & 6.8   & 2.9   & 1.8   & 0.8   & 5.4   & 1.3   & 7.2   & 3.1   & 7.9   & 4.3 \\
    TA-STVG~\cite{gu2025knowing}\textcolor{lightgray}{\textsubscript{[ICLR'25]}} & 12.9  & 7.0   & 9.0   & 3.9   & 10.2  & 3.2   & 13.7  & 7.6   & 14.9  & 10.3 \\
    LLaVA-ST~\cite{li2025llava}\textcolor{lightgray}{\textsubscript{[CVPR'25]}} & 21.5  & 10.8  & 14.6  & 7.0   & 17.0  & 5.0   & 22.7  & 11.7  & 24.8  & 15.9 \\
    Qwen3-VL-2B~\cite{qwen3}\textcolor{lightgray}{\textsubscript{[arXiv'25]}} & 27.5 & 15.2  & 22.4  & 11.3   & 19.8  & 6.0   & 29.3  & 16.1  & 33.4  & 23.7 \\
    ART-STVG~\cite{gu2026towards}\textcolor{lightgray}{\textsubscript{[ECCV'26]}} & 13.8  & 7.6   & 10.0  & 4.2   & 10.9  & 3.5   & 14.6  & 8.3   & 15.9  & 11.2 \\
    ScanFocus~\cite{chen2026scanfocus}\textcolor{lightgray}{\textsubscript{[ECCV'26]}} & 19.2  & 10.8  & 12.4  & 5.8   & 15.2  & 4.9   & 20.3  & 11.7  & 22.1  & 15.8 \\
    \hline
    \rowcolor[HTML]{E7E7FF}
    RET-STVG$_{\text{ST}}$ (ours) & 37.4  & 23.3  & 36.3  & 20.1  & 29.6  & 10.7  & 39.7  & 25.3  & 43.2  & 34.2 \\
    \rowcolor[HTML]{E7E7FF}
    RET-STVG$_{\text{CG}}$ (ours) & 39.4  & 27.0  & 38.2  & 25.2  & 31.1  & 12.4  & 41.7  & 29.3  & 45.4  & 39.6 \\
    \rowcolor[HTML]{E7E7FF}
    RET-STVG$_{\text{TA}}$ (ours) & 40.0  & 27.1  & 40.1  & 23.4  & 31.6  & 12.4  & 42.4  & 29.4  & 46.2  & 39.8 \\
    \Xhline{1.2pt}
    \end{tabular}}
  \label{tab:long_res}\vspace{-2mm}
\end{table*}%

\subsection{State-of-the-art Comparison}

We compare RET-STVG with several recent models with available codes on LongSTVG, including TubeDETR~\cite{TubeDETR}, STCAT~\cite{STCAT}, CG-STVG~\cite{cgstvg}, TA-STVG~\cite{gu2025knowing}, ScanFocus~\cite{chen2026scanfocus}, LLaVA-ST~\cite{li2025llava}, Qwen3-VL-2B (Instruct)~\cite{qwen3}, and ART-STVG~\cite{gu2026towards}. For fair comparison, all compared models are trained on LongSTVG using their original training settings and architectures without modifications.

\vspace{0.3em}
\noindent
\textbf{Overall Performance.} Tab.~\ref{tab:long_res} reports results of RET-STVG and its comparison with existing methods on LongSTVG$_{\text{Tst}}$. As shown, all three variants of RET-STVG show superior results than existing methods. Among them, RET-STVG$_{\text{TA}}$, developed on top of TA-STVG, achieves the best performance. It demonstrates 40.0\% m\_tIoU and 27.1\% m\_vIoU, surpassing the second best model Qwen3-VL-2B by 12.5\% and 11.9\%, respectively. Unlike Qwen3-VL-2B, which directly predicts the timestamps and spatial bounding boxes, our RET-STVG first retrieves the target-relevant temporal segment and then performs spatio-temporal target localization, effectively narrowing the temporal search space for better LF-STVG performance. In comparison with the recent ScanFocus, which utilizes a coarse-to-fine strategy focusing on temporal boundary refinement, our RET-STVG improves m\_tIoU and m\_vIoU by 20.8\% and 16.3\%, respectively. This highlights the benefit of leveraging a powerful MLLM for query-guided temporal retrieval to identify relevant content in LF-STVG. Notably, the recent LF-STVG model ART-STVG processing the video sequentially with temporal and spatial memories shows 13.8\% m\_tIoU and 7.6\% m\_vIoU. In contrast, RET-STVG$_{\text{TA}}$ surpasses it by 26.2\% and 19.5\%, respectively, revealing that explicitly retrieving target-relevant segments before grounding is particularly effective for LF-STVG.

Furthermore, RET-STVG consistently improves the performance of its adopted STVG models. Specifically, as displayed in Tab.~\ref{tab:long_res}, RET-STVG$_{\text{ST}}$, RET-STVG$_{\text{CG}}$, and RET-STVG$_{\text{TA}}$ improve the m\_tIoU of their corresponding baselines, STCAT, CG-STVG, and TA-STVG, from 5.3\% to 37.4\%, 6.8\% to 39.4\%, and 12.9\% to 40.0\%, respectively. By narrowing the temporal search space and providing the supplementary target cues, our framework enables more focused and informed grounding in long-term videos. These consistent improvements demonstrate the effectiveness and model-agnostic flexibility of RET-STVG for LF-STVG.

\vspace{0.3em}
\noindent
\textbf{Scale-based Performance.} Tab.~\ref{tab:long_res} further presents results and comparison across different target scales. As displayed in Tab.~\ref{tab:long_res}, our RET-STVG consistently outperforms existing approaches on all three subsets. Specifically, RET-STVG$_{\text{TA}}$ achieves 31.6\% m\_tIoU and 12.4\% m\_vIoU on small targets, outperforming the best method LLaVA-ST by 14.6\% and 7.4\%, respectively. For medium targets, RET-STVG$_{\text{TA}}$ achieves 42.4\% m\_tIoU and 29.4\% m\_vIoU, with improvements of 19.7\% and 17.7\% over LLaVA-ST. On large targets, it further shows 46.2\% m\_tIoU and 39.8\% m\_vIoU, surpassing all existing methods. We observe that all methods generally perform better on larger targets, indicating the greater difficulty of grounding small objects. Nevertheless, RET-STVG maintains substantial advantages across different target scales, evidencing its effectiveness for LF-STVG.

\begin{table}[!t]
  \centering
  \setlength{\tabcolsep}{1pt}
  \caption{Ablation on different sampling strategies.}\vspace{-2mm}
  \hspace*{-1mm}
  \resizebox{0.98\linewidth}{!}{
    \begin{tabular}{cccccc}
    \Xhline{1.2pt}
    &   & m\_tIoU & m\_vIoU & vIoU@0.3 & vIoU@0.5 \\
    \hline\hline
    \ding{182}   & Uniform & 32.7  & 20.1  & 31.0  & 15.4 \\
    \ding{183}  & CLIP-based Top-$N_s$ & 35.3  & 21.9  & 33.9  & 18.3 \\
    \rowcolor[HTML]{E8F3FF}
    \ding{184}  & CLIP-based ITS & 37.4  & 23.3  & 36.3  & 20.1 \\
    \Xhline{1.2pt}
    \end{tabular}}
  \label{tab:sampling}\vspace{-2mm}
\end{table}%

\begin{table}[!t]
  \centering
  \setlength{\tabcolsep}{1pt}
  \caption{Ablation on query enhancement.}\vspace{-2mm}
  \hspace*{-1mm}
  \resizebox{0.98\linewidth}{!}{
    \begin{tabular}{cccccc}
    \Xhline{1.2pt}
     & & m\_tIoU & m\_vIoU & vIoU@0.3 & vIoU@0.5 \\
    \hline\hline
    \ding{182} & w/ initial query & 36.0 & 22.4  & 34.9 & 19.3 \\
    \rowcolor[HTML]{E8F3FF}
    \ding{183} & w/ enhanced query & 37.4 & 23.3 & 36.3 & 20.1 \\
    \Xhline{1.2pt}
    \end{tabular}}
  \label{tab:enh_query}\vspace{-2mm}
\end{table}%

\subsection{Ablation Study}

To better understand RET-STVG, we conduct ablation studies using RET-STVG$_\text{ST}$ on LongSTVG to analyze different designs. Our final configuration is highlighted in light blue.

\vspace{0.3em}
\noindent
\textbf{Ablation of Sampling Strategy.} In RET-STVG, we apply a query-guided inverse transform sampling (ITS) strategy for MLLM-base temporal retrieval. To investigate its effectiveness, we compare it with two alternative strategies, including uniform sampling, which uniformly selects $N_s$ frames from the video, and CLIP-based Top-$N_s$ sampling, which selects the $N_s$ frames with the highest frame-query similarity scores. As shown in Tab.~\ref{tab:sampling}, ITS achieves the best performance across all metrics with 37.4\% m\_tIoU and 23.3\% m\_vIoU (\ding{184}), outperforming uniform sampling (\ding{182}) by 4.7\% and 3.2\%, respectively. Compared to CLIP-based Top-$N_s$ (\ding{183}), ITS further improves these metrics by 2.1\% and 1.4\%. These results demonstrate ITS effectively balances frame-query relevance and temporal coverage, leading to more accurate temporal retrieval and subsequent grounding.

\vspace{0.3em}
\noindent
\textbf{Query Enhancement.} In RET-STVG, we leverage MLLM to extract supplementary target textual cues for enhancing original query in subsequent grounding. To investigate this design, we conduct an ablation study in Tab.~\ref{tab:enh_query} to compare grounding performance using the original query (\ding{182}) and our enhanced query (\ding{183}). As shown, incorporating supplementary textual cues improves m\_tIoU and m\_vIoU from 36.0\% and 22.4\% to 37.4\% and 23.3\%, respectively, yielding gains of 1.4\% and 0.9\%. These improvements reveal that supplementary textual cues provide additional target information, facilitating more accurate spatio-temporal grounding.

\begin{table}[!t]
  \centering
  \setlength{\tabcolsep}{6pt}
  \caption{Ablation on number $N_s$ of sampled frames.}\vspace{-2mm}
  \hspace*{-1mm}
  \resizebox{0.98\linewidth}{!}{
    \begin{tabular}{cccccc}
    \Xhline{1.2pt}
    &  & m\_tIoU & m\_vIoU & vIoU@0.3 & vIoU@0.5 \\
    \hline\hline
    \ding{182}     & $N_s=64$    & 34.8  & 21.8  & 34.1  & 17.6 \\
    \rowcolor[HTML]{E8F3FF}
    \ding{183}     & $N_s=128$   & 37.4  & 23.3  & 36.3  & 20.1 \\
    \ding{184}     & $N_s=256$   & 37.9  & 24.1  & 37.1  & 21.0 \\
    \Xhline{1.2pt}
    \end{tabular}}
  \label{tab:num_frame}\vspace{-2mm}
\end{table}%

\begin{table}[!t]
  \centering
  \setlength{\tabcolsep}{6pt}
  \caption{Ablation on $\alpha$ in temporal expansion.}\vspace{-2mm}
  \hspace*{-1mm}
  \resizebox{0.98\linewidth}{!}{
    \begin{tabular}{rccccc}
    \Xhline{1.2pt}
    &       & m\_tIoU & m\_vIoU & vIoU@0.3 & vIoU@0.5 \\
    \hline\hline
    \ding{182}     & $\alpha=0$     & 36.2 & 22.1 & 34.8  & 18.9 \\
    \rowcolor[HTML]{E8F3FF}
    \ding{183}     & $\alpha=0.25$  & 37.4 & 23.3 & 36.3 & 20.1 \\
    \ding{184}     & $\alpha=0.5$   & 35.6 & 22.1 & 34.5 & 16.4 \\
    \Xhline{1.2pt}
    \end{tabular}}
  \label{tab:tem_exp}\vspace{-3mm}
\end{table}%

\vspace{0.3em}
\noindent
\textbf{Number $N_s$ of Sampled Frames.} The number $N_s$ determines how much visual information is utilized for grounding. We conduct an ablation study in Tab.~\ref{tab:num_frame} to investigate the impact of $N_s$ on RET-STVG performance. As displayed in Tab.~\ref{tab:num_frame}, increasing $N_s$ from 64 to 128 improves m\_tIoU and m\_vIoU from 34.8\% and 21.8\% to 37.4\% and 23.3\% (\ding{182} \emph{v.s.} \ding{183}), respectively, as more frames provide richer visual information for temporal retrieval. Further increasing $N_s$ to 256 yields only marginal improvements (\ding{184}) with 0.5\% and 0.8\% gains in m\_tIoU and m\_vIoU, while introducing higher computational costs. Therefore, we set $N_s=128$ to balance performance and computational efficiency.

\vspace{0.3em}
\noindent
\textbf{Temporal Expansion.} We analyze the impact of expansion ratio $\alpha$ in Tab.~\ref{tab:tem_exp}. As shown, setting $\alpha=0.25$ (\ding{183}) achieves the best performance, improving m\_tIoU and m\_vIoU from 36.2\% and 22.1\% without temporal expansion ($\alpha=0$; \ding{182}) to 37.4\% and 23.3\%, respectively. This shows moderate expansion provides additional temporal context and compensates for potential inaccuracies in temporal retrieval. However, further increasing $\alpha$ to 0.5 (\ding{184}) degrades performance, potentially due to the introduction of excessive irrelevant content. Therefore, we set $\alpha=0.25$ to balance temporal context preservation and localization accuracy.

\renewcommand{\arraystretch}{0.98}
\begin{table}[!t]
  \centering
  \setlength{\tabcolsep}{4pt}
  \caption{Results on SF-STVG benchmarks.}\vspace{-2mm}
  \resizebox{0.98\linewidth}{!}{
    \begin{tabular}{rcccc}
    \Xhline{1.2pt}
    & \multicolumn{2}{c}{HC-STVGv1} & \multicolumn{2}{c}{HC-STVGv2} \\
    \cmidrule(lr){2-3}\cmidrule(lr){4-5}
    Method & m\_tIoU & m\_vIoU & m\_tIoU & m\_vIoU \\
    \hline\hline
    TubeDETR~\cite{TubeDETR}\textcolor{lightgray}{\textsubscript{[CVPR'22]}} & 43.7  & 32.4  & 53.9  & 36.4 \\
    STCAT~\cite{STCAT}\textcolor{lightgray}{\textsubscript{[NeurIPS'22]}} & 49.4  & 35.1  & 56.6  & 36.9 \\
    CG-STVG~\cite{cgstvg}\textcolor{lightgray}{\textsubscript{[CVPR'24]}} & 52.8  & 38.4  & 60.0  & 39.5 \\
    TA-STVG~\cite{gu2025knowing}\textcolor{lightgray}{\textsubscript{[ICLR'25]}} & 53.0  & 39.1  & 60.4  & 40.2 \\
    ART-STVG~\cite{gu2026towards}\textcolor{lightgray}{\textsubscript{[ECCV'26]}} & 53.2  & 39.5  & 59.2  & 39.2 \\
    ScanFocus~\cite{chen2026scanfocus}\textcolor{lightgray}{\textsubscript{[ECCV'26]}} & 55.5  & 41.8  & 62.4  & 41.7 \\
    \hline
    \rowcolor[HTML]{E7E7FF}
    RET-STVG$_{\text{ST}}$ (ours) & 59.9  & 42.9  & 59.7  & 38.4 \\
    \rowcolor[HTML]{E7E7FF}
    RET-STVG$_{\text{CG}}$ (ours) & 62.3  & 44.4  & 63.2  & 40.8 \\
    \rowcolor[HTML]{E7E7FF}
    RET-STVG$_{\text{TA}}$ (ours) & 63.2  & 45.0  & 63.6  & 41.7 \\
    \Xhline{1.2pt}
    \end{tabular}}
  \label{tab:res_sf}\vspace{-2mm}
\end{table}%

\subsection{Comparison on Short-Form STVG}

To evaluate the generalizability of RET-STVG, we conduct experiments on two widely used SF-STVG datasets, including HC-STVGv1 and HC-STVGv2. For fair comparison, all approaches are trained on their corresponding short-form training sets without using LongSTVG. As shown in Tab.~\ref{tab:res_sf}, RET-STVG$_{\text{TA}}$ demonstrates state-of-the-art performance on HC-STVGv1, obtaining 63.2\% m\_tIoU and 45.0\% m\_vIoU, outperforming previous methods. On HC-STVGv2, RET-STVG$_{\text{TA}}$ shows the best performance with 63.6\% m\_tIoU and 41.7\% m\_vIoU. These results demonstrate that our retrieval-then-grounding framework is effective not only for the long-form videos but also for SF-STVG, revealing its generalizability across different video durations.

Due to space limitation, please see \emph{supplementary material} for more discussion, analysis, and experiments.

\section{Conclusion}

In this paper, we introduce LongSTVG, a large-scale benchmark for long-form spatio-temporal video grounding, comprising 8,695 sequences with 105.7M frames across 301 object categories. LongSTVG provides dedicated long-form data for both training and evaluation, facilitating future LF-STVG research. To encourage future research, we propose RET-STVG, a retrieval-then-ground framework that combines query-guided temporal retrieval with model-agnostic spatio-temporal grounding. Experiments demonstrate that RET-STVG outperforms existing methods on LongSTVG while achieving state-of-the-art performance on SF-STVG datasets. We hope that our LongSTVG and RET-STVG will serve as valuable resources for LF-STVG.

\section*{LLM Usage Statement}
In this work, the LLM tool is used solely for language polishing and readability improvement. We do not use LLM to generate datasets, produce experimental results, formulate mathematical claims, design experiments, implement methods, analyze results, or conduct the final interpretation of the findings. All LLM-assisted text has been carefully reviewed, revised, and verified by the authors, who take full responsibility for the final content of this work.

{
    \small
    \bibliographystyle{ieeenat_fullname}
    \bibliography{main}
}


\end{document}